\documentclass[letterpaper, 10 pt, conference]{ieeeconf}  

\usepackage{xcolor}

\usepackage{graphicx}
\usepackage{amsmath}
\usepackage{mathtools}
\usepackage{bbold}
\usepackage{subcaption}
\usepackage{hyperref}

\definecolor{momen}{RGB}{0, 114, 188}
\definecolor{julia}{RGB}{217, 83, 25}

\usepackage[normalem]{ulem}

\newif\ifanonymous
\anonymousfalse  

\IEEEoverridecommandlockouts                              

\title{\LARGE \bf
Learn Your Geometry: Camera Geometry-Aware Multi-View Transformers for View-Robust Robot Imitation Policies

}

\ifanonymous
\author{}

\else
\author{Momen Khalil$^{1,2*}$, Julia Duerr$^{1,2*}$, Johannes Hechtl$^{1}$, Philipp Schmitt$^{1}$, Benjamin Busam$^{2}$ and Slobodan Ilic$^{1,2}$
\thanks{*These authors contributed equally to this work.}
\thanks{$^{1}$Siemens Research and Predevelopment.}%
\thanks{$^{2}$Technical University of Munich.}
}
\fi

\begin{document}

\maketitle
\thispagestyle{empty}
\pagestyle{empty}

\begin{abstract}

Vision-based robot imitation policies are often sensitive to changes in camera
configuration, limiting generalization beyond the viewpoints observed during
training. Existing approaches either rely on the policy to infer geometry from
visual observations or incorporate camera calibration through absolute geometric
encodings. However, how camera geometry should be represented within a robot
policy to support viewpoint generalization remains an open question.

We introduce \textbf{Cam-GRIP} (\textbf{Cam}era-\textbf{G}eometry-aware
\textbf{R}obot \textbf{I}mitation \textbf{P}olicy), a method that incorporates Relative Projective Camera Encoding into the multi-view transformer encoder of robot imitation policies. This mechanism leverages calibrated camera intrinsics and extrinsics to modulate self-attention according to the projective relationships among camera frustums, thereby encouraging geometrically coherent feature aggregation across views.

We further introduce a controlled evaluation protocol designed to assess
robustness to out-of-distribution shifts in camera intrinsics and extrinsics.
Cam-GRIP consistently outperforms existing baselines under both nominal and
shifted camera configurations, demonstrating the value of relative projective
camera conditioning for viewpoint-generalizable robot imitation policies.
\end{abstract}


\section{INTRODUCTION}

Robot imitation policies have made substantial progress in recent years~\cite{zhao2023act}\cite{chi2024diffusionpolicy}\cite{black2024pi0}. Many of these methods learn a direct mapping from RGB observations to robot actions, which avoids hand-engineered perception pipelines and enables end-to-end learning from demonstrations~\cite{brohan2023rt1}\cite{shridhar2023perceiveractor}. In practice, however, such policies are often tightly coupled to the visual conditions under which the training data were collected~\cite{walke2023bridgedata}\cite{fang2024rh20t}\cite{khazatsky2024droid}. When image observations are the sole input, the policy must either implicitly infer camera geometry from appearance or rely on correlations between viewpoint, scene layout, and actions. This dependence can lead to severe performance degradation under changes in camera configuration at deployment~\cite{pluckerpolicy}.

This issue is particularly restrictive in robotics, where even moderate changes in camera placement can alter scene appearance sufficiently to impair policy execution, and transfer to a new setup may introduce entirely new viewpoints or different camera models~\cite{pluckerpolicy}. As a result, adapting a policy to a new embodiment or workspace often requires collecting additional data and retraining~\cite{kim2024openvla}\cite{ghosh2024octo}. Robustness to viewpoint variation is therefore central to practical deployment and to the broader goal of cross-embodiment transfer.

Camera geometry offers a principled way to relate visual observations to the underlying 3D scene~\cite{prope}\cite{vggt}. This raises a natural question: how can calibrated camera information be incorporated into a robot imitation policy so that visual observations are grounded geometrically rather than treated as viewpoint-specific image patterns? In this work, we study camera-geometry conditioning for multi-view robot imitation policies and examine its effect on robustness to viewpoint variation.

The recent work \emph{Do You Know Where Your Camera Is?}~\cite{pluckerpolicy} demonstrates that explicitly conditioning RGB robot policies
on camera geometry can substantially improve viewpoint generalization. Specifically, they incorporate camera information through per-pixel Pl\"ucker ray embeddings, which
are appended to visual inputs as token-level geometric features. This raises a
more specific question: do the representation and insertion point used for
camera conditioning determine how well a policy generalizes beyond the camera
configurations observed during training?

\begin{figure}[!t]
    \centering
    \includegraphics[width=0.9\linewidth]{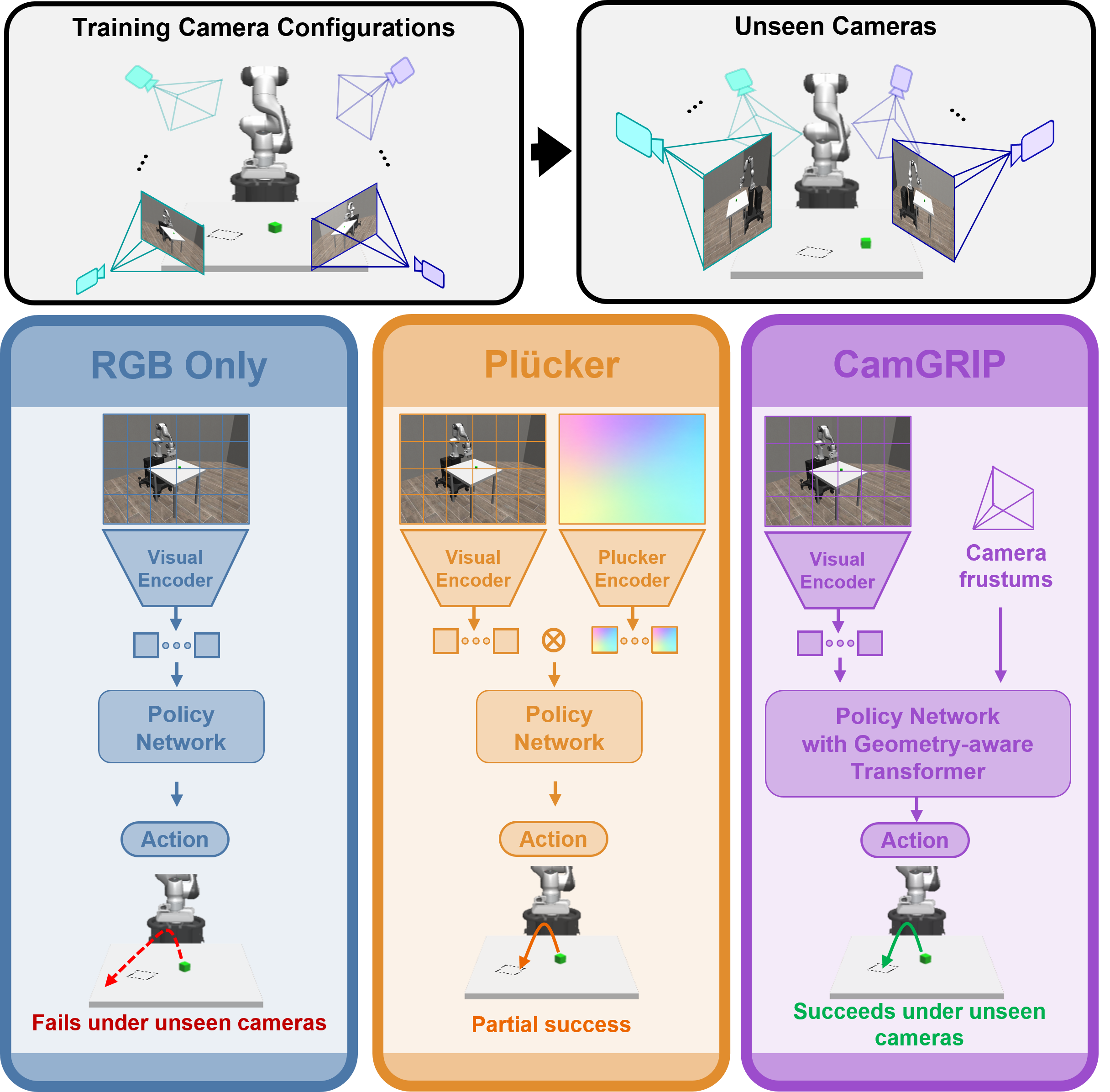}
    \caption{\textbf{Robot imitation under unseen camera configurations.}
    RGB-only and Pl\"ucker-conditioned policies are more prone to failure when
    the camera configuration differs from training, whereas Cam-GRIP's relative
    projective conditioning helps maintain successful execution.}
    \label{fig:teaser}
\end{figure}

To investigate this question, we introduce Cam-GRIP (\textbf{Cam}era-\textbf{G}eometry-aware \textbf{R}obot \textbf{I}mitation \textbf{P}olicy) Fig.~\ref{fig:teaser}, which integrates relative projective camera conditioning~\cite{prope} into
the multi-view visual self-attention of a robot imitation policy. Unlike~\cite{pluckerpolicy},
which provides per-pixel Pl\"ucker ray features at the visual-token level,
Cam-GRIP conditions token interactions using relative projective relationships
between calibrated camera frustums. We hypothesize that conditioning multi-view token interactions on relative camera relationships can
generalize more effectively to unseen camera configurations than conditioning
based on per-pixel Pl\"ucker rays. To test this, we evaluate both approaches under standard and out-of-distribution settings, including unseen camera positions and intrinsics, to assess not only interpolation across seen configurations but also generalization to previously unseen viewpoints and more severe distribution shifts. Our results show that Cam-GRIP outperforms the baselines in the main evaluation setting while exhibiting stronger robustness to more extreme viewpoint shifts.

Specifically, our contributions are as follows:
\begin{itemize}
    \item We introduce \textbf{Cam-GRIP}, a camera-geometry-aware extension for
    multi-view robot imitation learning that conditions transformer-based visual
    fusion on relative projective camera representations.

    \item We integrate this representation into the ACT policy~\cite{zhao2023act} by conditioning
    visual self-attention on camera intrinsics and extrinsics, without modifying
    the underlying imitation-learning objective.

    \item We introduce an extended evaluation protocol for camera-conditioned robot
    policies that assesses generalization both within the nominal training
    distribution and under shifts in camera intrinsics and extrinsics, enabling a
    more direct evaluation of viewpoint generalization under deployment-oriented
    conditions.
\end{itemize}

\section{RELATED WORK}

\subsection{Imitation Learning}



Imitation learning is a widely used and sample-efficient approach for acquiring visuomotor policies from demonstrations, particularly in robotic manipulation
settings~\cite{zhao2023act}\cite{ghosh2024octo}\cite{kim2024openvla}\cite{openxembodiment2024rtx}\cite{black2024pi0}\cite{chi2024diffusionpolicy}. Action Chunking Transformers
(ACT)~\cite{zhao2023act}, which provide the policy backbone in our experiments,
predict short action sequences using a transformer-based conditional variational
autoencoder. More recently, large-scale vision-language-action and foundation-style policies have extended imitation learning across broader task distributions and heterogeneous embodiments~\cite{brohan2023rt1}\cite{brohan2023rt2}\cite{black2024pi0}\cite{shukor2025smolvla}\cite{kim2024openvla}.

Despite differences in action parameterization, scale, and
supervision, many of these methods process visual observations through transformer-based fusion
modules. Our method operates at this visual-fusion stage while leaving the imitation-learning objective and action-prediction mechanism unchanged. While instantiated within ACT, the proposed conditioning mechanism is applicable to other transformer-based policies that fuse observations from multiple calibrated views.

\subsection{Camera Geometry Encoding}

When camera calibration is available, image features can be grounded geometrically by augmenting them with camera-dependent information. A common approach is to use raymaps, which associate each pixel with its corresponding camera ray in 3D~\cite{raymaps1}\cite{raymaps2}. In their basic form, raymaps encode each ray through its origin and direction, whereas Pl\"ucker raymaps replace the origin term with the ray moment, yielding a 6D line representation that is invariant to the choice of point along the ray~\cite{plucker1}\cite{plucker2}.

Ray-based encodings provide token-wise geometric information whose values vary
with camera configuration. Their effectiveness for camera configurations beyond
those observed during training therefore depends on how a policy uses these
camera-dependent features. Moreover, ray-based encodings describe individual
rays rather than explicitly representing relative projective transformations
between complete camera frustums~\cite{prope}.

Related work in multi-view transformers has explored more expressive geometry-aware encodings. CAPE~\cite{cape} introduces camera-aware positional encoding in camera-view coordinates, and GTA~\cite{gta} incorporates relative geometric transformations directly into attention. PRoPE~\cite{prope} instead represents camera frustums through a relative projective positional encoding that captures both intrinsics and extrinsics without relying on an absolute ray parameterization. It has shown strong results in tasks such as novel view synthesis and stereo depth estimation~\cite{prope}, demonstrating the utility of relative projective geometry for multi-view visual reasoning. This makes it a natural candidate for multi-view policy learning, where the model must relate observations across cameras with differing viewpoints and camera models.

\subsection{View-Robust Robot Policies}

Viewpoint robustness has long been a goal in robot learning. One route is to use RGB-D observations and construct explicit 3D scene representations~\cite{peri2024pointcloud}\cite{gervet2023act3d}\cite{tian2025pdfactor}. Such approaches benefit from explicit spatial structure, but they depend on high-quality, often expensive depth sensors and/or reliable 3D reconstruction. In practice, depth sensing can be unreliable, particularly in the presence of reflective or transparent surfaces, occlusions, and adverse lighting conditions~\cite{depth-limit}\cite{depth-limit2}.

RGB-only policies remain attractive because they are easier to deploy and align naturally with existing large-scale RGB-based datasets~\cite{brohan2023rt1}\cite{nair2023r3m}. Existing RGB approaches often seek viewpoint robustness implicitly through large-scale camera randomization during training or through synthetic viewpoint augmentation~\cite{khazatsky2024droid}\cite{roboset2023}\cite{fang2024rh20t}\cite{walke2023bridgedata} \cite{ze2024dp3}\cite{ke2024diffuseractor}. While useful, such strategies require sufficient coverage of the target camera distribution, do not expose the underlying geometry explicitly, and often rely on models with enough capacity to infer these relationships implicitly from data alone.

A more direct alternative is to condition the policy on camera information
explicitly. The closest prior work is \emph{Do You Know Where Your Camera Is?}~\cite{pluckerpolicy}, which conditions RGB robot policies on per-pixel
Pl\"ucker ray embeddings. This work demonstrates that explicit camera conditioning
can substantially improve viewpoint generalization over unconditioned RGB policies.

It augments individual visual tokens with per-pixel Pl\"ucker ray features. In contrast, Cam-GRIP conditions
multi-view self-attention on relative projective transformations between
calibrated camera frustums. The two approaches therefore differ both in their
geometric representation and in the point at which calibration enters the
policy. We evaluate whether this distinction improves generalization when camera
configurations deviate from those observed during training, extending beyond
nominal held-out poses to controlled shifts in camera intrinsics and extrinsics.

\section{METHOD}

\begin{figure*}[t]
    \vspace{0.5em}
    \centering
    \includegraphics[width=0.92\textwidth]{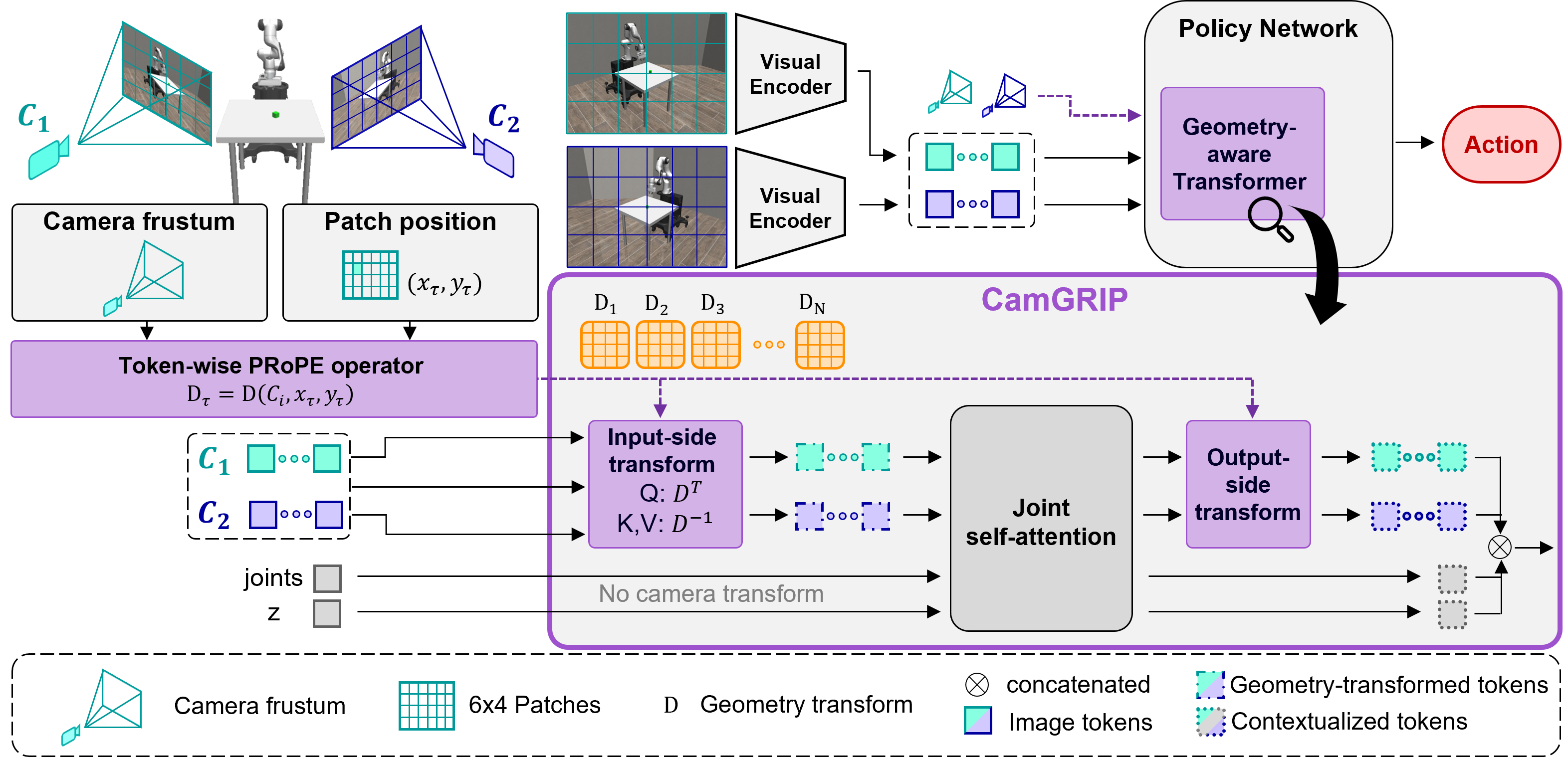}
    \caption{\textbf{Cam-GRIP architecture:} Cam-GRIP incorporates relative projective
camera encoding into ACT’s multi-view encoder by transforming image-token queries, keys, and values using calibration- and patch-dependent operators.
Attention is computed jointly with untransformed proprioceptive and latent tokens, and an output-side transform maps the attended image features back to
the original feature space for action prediction.}
    \label{fig:camgrip}
\end{figure*}

\subsection{Problem Setup}

We consider multi-view robot imitation learning from synchronized, calibrated RGB observations. At each time step \(t\), the policy receives observations
\[
o_t
=
\left(
    \{I_t^{(i)}\}_{i=1}^{N},
    s_t
\right),
\]
where \(I_t^{(i)} \in \mathbb{R}^{H \times W \times 3}\) is the RGB image from
camera \(i\), \(N\) is the number of synchronized cameras, and \(s_t\) is the
robot proprioceptive state. Each camera \(i\) is calibrated by an intrinsic
matrix \(K_i \in \mathbb{R}^{3 \times 3}\) and a world-to-camera extrinsic
transformation \(T_i^{cw} \in SE(3)\), which maps points from the world frame to
the coordinate frame of camera \(i\). 
We define the corresponding homogeneous projective camera representation as
\begin{equation}
\widetilde{P}_i =
\begin{bmatrix}
K_i & \mathbf{0}_{3\times1} \\
\mathbf{0}_{1\times3} & 1
\end{bmatrix}
T_i^{cw}
\in \mathbb{R}^{4\times4},
\end{equation}
which jointly incorporates the intrinsic and extrinsic camera parameters.

Our goal is to condition a multi-view imitation policy on
\(\{\widetilde{P}_i\}_{i=1}^{N}\) such that it can use calibrated camera geometry when predicting robot actions and generalize more reliably across changes in camera intrinsics and extrinsics.

\subsection{Relative Projective Camera Encoding for Robot Policies}

\subsubsection{Relative Projective Camera Encoding}

To condition multi-view self-attention on calibrated camera geometry, we adopt
PRoPE~\cite{prope}, a relative positional encoding defined over camera
frustums. PRoPE is applied independently to each attention head; let \(d\) denote the per-head query, key, and value feature dimension, which is assumed to be divisible by \(8\). For each visual token \(\tau\), let \(i(\tau)\) denote its associated camera and \((x_\tau,y_\tau)\) its 2D patch coordinates. PRoPE constructs a token-dependent transformation


\begin{equation}
D_\tau^{\mathrm{PRoPE}}
=
\begin{bmatrix}
    D_\tau^{\mathrm{Proj}} & 0 \\
    0 & D_\tau^{\mathrm{RoPE}}
\end{bmatrix}
\in \mathbb{R}^{d \times d},
\label{eq:prope-operator}
\end{equation}
where the projective component is
\begin{equation}
D_\tau^{\mathrm{Proj}}
=
 I_{d/8} \otimes \widetilde{P}_{i(\tau)}
\in \mathbb{R}^{d/2 \times d/2},
\label{eq:prope-projective}
\end{equation}
and the spatial component is
\begin{equation}
D_\tau^{\mathrm{RoPE}}
=
\begin{bmatrix}
    \operatorname{RoPE}_{d/4}(x_\tau) & 0 \\
    0 & \operatorname{RoPE}_{d/4}(y_\tau)
\end{bmatrix}
\in \mathbb{R}^{d/2 \times d/2},
\label{eq:prope-rope}
\end{equation}

where \(\operatorname{RoPE}_{d/4}(\cdot)\) constructs a
\(d/4 \times d/4\) rotary embedding for the corresponding patch coordinate \cite{rotary}. Hence, \(D_\tau^{\mathrm{PRoPE}}\) combines a projective transformation induced by camera intrinsics and extrinsics with a 2D spatial encoding within each image.

Let
\[
\mathcal{D}
=
\left[
    D_1^{\mathrm{PRoPE}},
    \ldots,
    D_{N_{\mathrm{tok}}}^{\mathrm{PRoPE}}
\right]
\]
denote the collection of token-wise transformations for the
\(N_{\mathrm{tok}}\) visual tokens. Given visual-token features
\(X \in \mathbb{R}^{N_{\mathrm{tok}} \times d_{\mathrm{model}}}\), standard
multi-head self-attention projects \(X\) into per-head query, key, and value features. PRoPE first transforms these features token-wise as

\[
\widehat{Q} = \mathcal{D}^{\top}\odot Q,\qquad
\widehat{K} = \mathcal{D}^{-1}\odot K,\qquad
\widehat{V} = \mathcal{D}^{-1}\odot V,
\]
where \(\odot\) denotes token-wise application of the corresponding
transformation matrices. It then performs attention in the transformed feature
space:
\begin{equation}
\mathrm{Attn}^{\mathrm{PRoPE}}(Q,K,V)
=
\mathcal{D}\odot
\mathrm{Attn}(\widehat{Q},\widehat{K},\widehat{V}).
\label{eq:prope-attention}
\end{equation}

For a query token \(\tau_1\) attending to a value token \(\tau_2\), this
construction modulates the aggregated value by the relative transformation
\begin{equation}
D_{\tau_1}^{\mathrm{PRoPE}}
\left(D_{\tau_2}^{\mathrm{PRoPE}}\right)^{-1}.
\label{eq:prope-relative}
\end{equation}
Thus, token interactions depend explicitly on the relative projective
relationship between their cameras, while retaining the relative 2D
patch-position encoding within each view. We adopt the operator from PRoPE and
refer to the original work for its derivation and theoretical properties.

\subsubsection{Integration into Multi-View Robot Policies}
We instantiate our method using ACT~\cite{zhao2023act} as the base robot imitation policy,
integrate PRoPE~\cite{prope} into its multi-view transformer encoder, and refer to the resulting model as \textbf{Cam-GRIP}. An overview of the full architecture and the integration of PRoPE is shown in Fig.~\ref{fig:camgrip}.
At time step \(t\), the RGB observations from all cameras are encoded into visual
tokens
\[
Z_t^{\mathrm{img}}
=
\left\{
    z_t^{(i,\ell)}
    \mid
    i=1,\dots,N,\;
    \ell=1,\dots,L
\right\},
\]
where \(i\) indexes the camera and \(\ell\) indexes the spatial token within that
view. In addition, the policy includes explicit non-image tokens consisting of a proprioceptive token derived from \(s_t\) and the
ACT latent token. The full input sequence to the fusion transformer is
\[
X_t
=
\left[
    Z_t^{\mathrm{img}};
    \; z_t^{\mathrm{prop}};
    \; z_t^{\mathrm{lat}}
\right].
\]

PRoPE is applied only to the image-token subset \(Z_t^{\mathrm{img}}\) within
the self-attention layers of the multi-view encoder. For each image token
\(z_t^{(i,\ell)}\), the corresponding PRoPE operator is constructed from the
calibration of camera \(i\) and the patch coordinates of spatial location
\(\ell\), and is used to transform the associated query, key, and value
features according to \(\mathrm{Attn}^{\mathrm{PRoPE}}\). The non-image tokens
\(z_t^{\mathrm{prop}}, z_t^{\mathrm{lat}}\) are not
themselves transformed by PRoPE. However, attention is computed jointly over
the entire sequence, so these tokens still interact with geometry-conditioned
visual features. This yields a direct mechanism for camera conditioning, whereby visual self-attention is conditioned on calibrated intrinsics and extrinsics through the relative projective operator. After self-attention is computed in the transformed space, the relative projective operator is applied on the output side only at the image-token positions. This maps the attended image-token features back to the original feature space while preserving the geometry-conditioned interactions induced during attention. The proprioceptive and latent tokens are not projectively transformed, and their outputs remain in the standard feature space. The resulting sequence therefore consists of geometry-conditioned image features together with the updated non-image tokens. The remainder of the policy is unchanged:
the fused representation is processed by the ACT decoder to predict the robot action
chunk. Since the modification is localized to the multi-view transformer, the same relative projective conditioning can in principle be incorporated into other robot policies that rely on transformer-based multi-view visual fusion.

\subsection{Benchmark and Evaluation Protocol} 
\subsubsection{Baseline Benchmark} 
\begin{figure}[htbp]
  \centering

  \begin{subfigure}{0.45\linewidth}
    \centering
    \includegraphics[width=\linewidth]{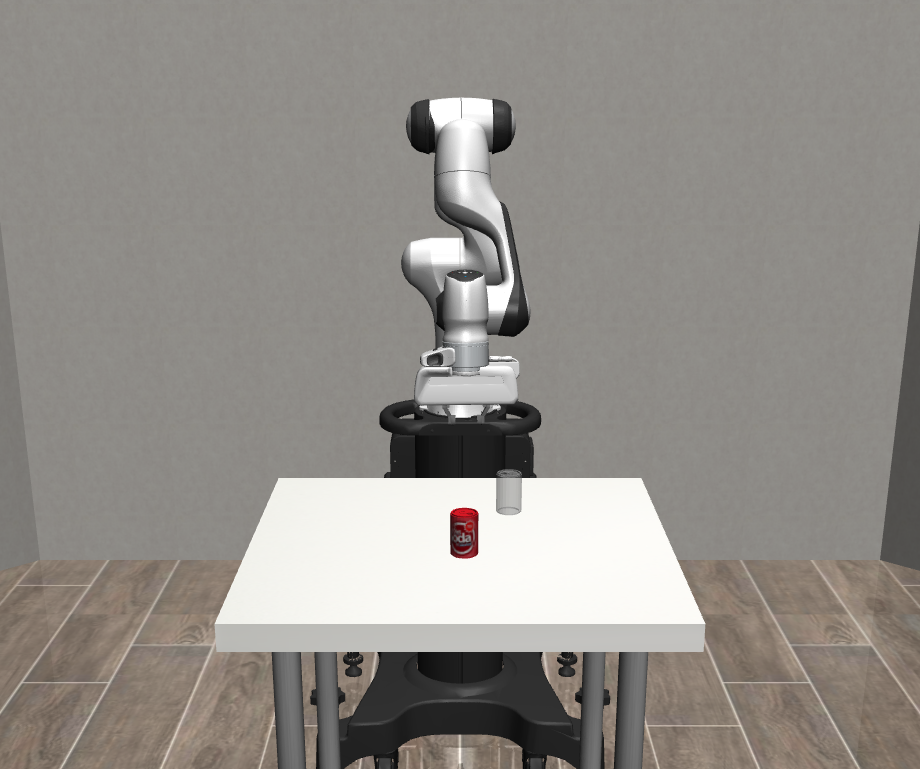}
    \caption{Pick Place Can}
  \end{subfigure}%
  \hspace{2pt}
  \begin{subfigure}{0.45\linewidth}
    \centering
    \includegraphics[width=\linewidth]{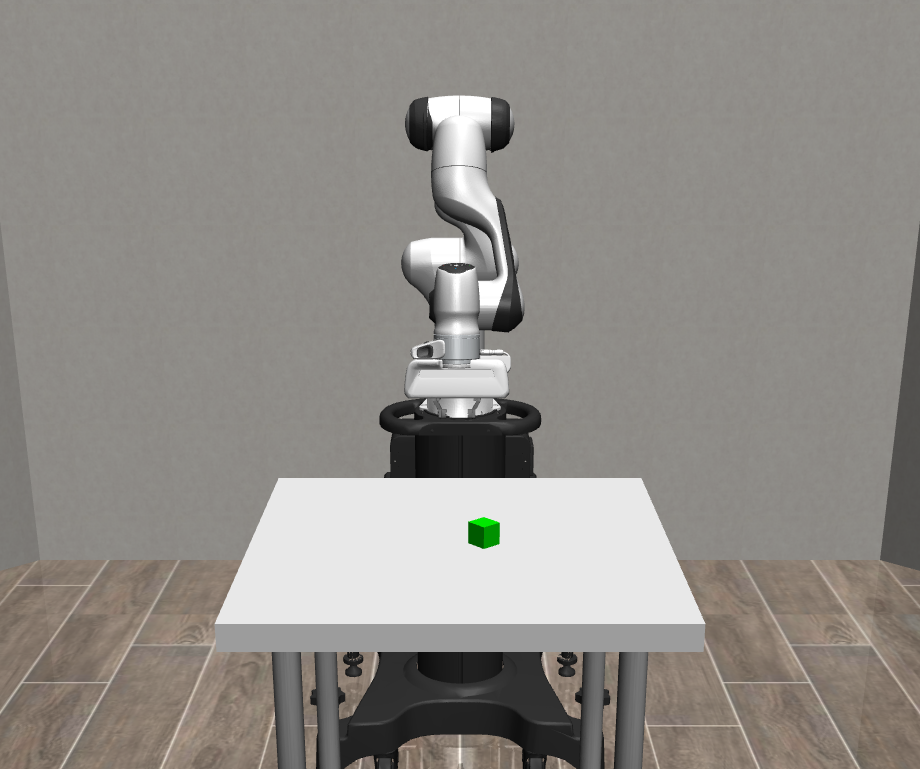}
    \caption{Lift}
  \end{subfigure}

  \vspace{2pt}

  \begin{subfigure}{0.45\linewidth}
    \centering
    \includegraphics[width=\linewidth]{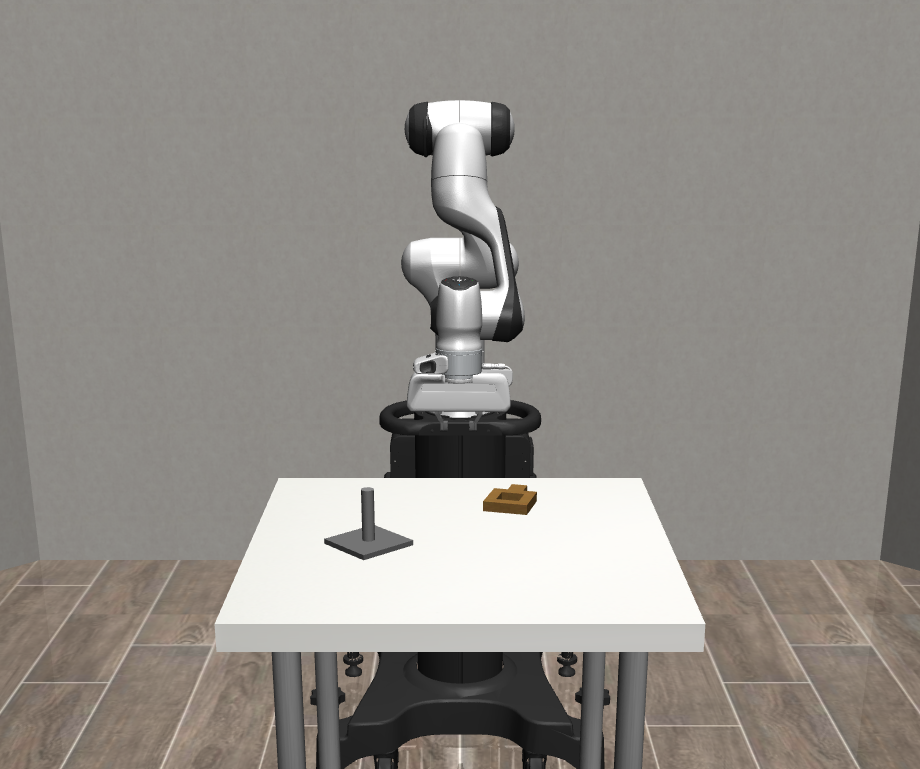}
    \caption{Assembly Square}
  \end{subfigure}%
  \hspace{2pt}
  \begin{subfigure}{0.45\linewidth}
    \centering
    \includegraphics[width=\linewidth]{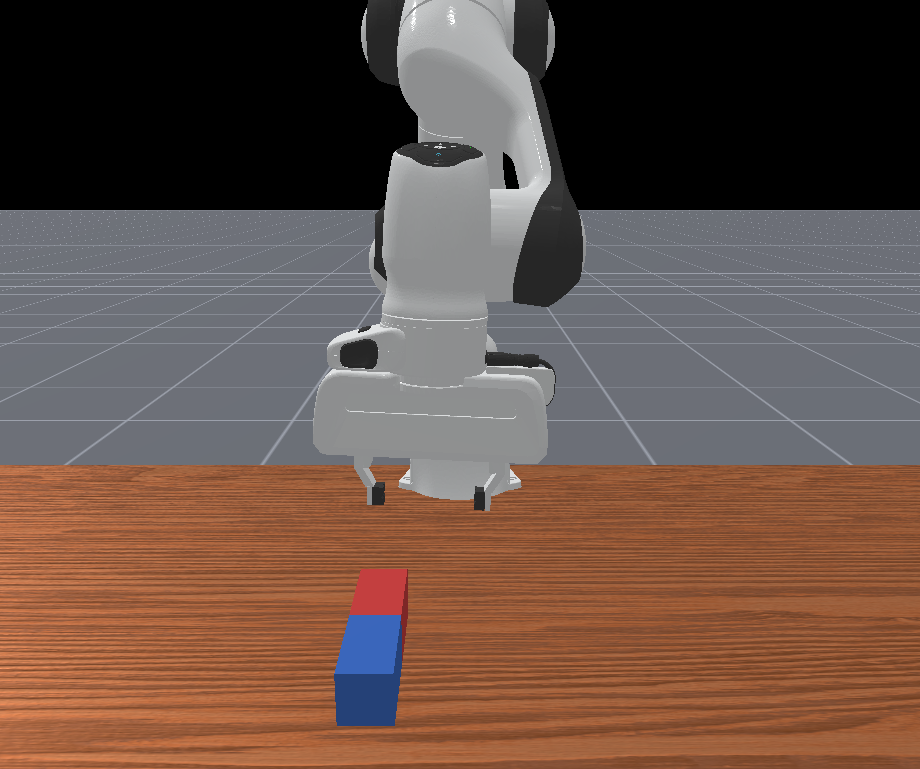}
    \caption{Lift Upright}
  \end{subfigure}

  \caption{Overview of the four benchmark manipulation tasks used in our experiments.}
  \label{fig:4tasks}
\end{figure}

We build on the benchmark and experimental design introduced in \emph{Do You Know Where Your Camera Is?}~\cite{pluckerpolicy} to maintain direct comparability with the strongest prior work on explicit camera conditioning for robot imitation policies. We evaluate the \emph{Lift}, \emph{PickPlaceCan}, and \emph{AssemblySquare} tasks from RoboSuite~\cite{robosuite2020}, and the \emph{LiftUpright} task from ManiSkill~\cite{gu2023maniskill2};
Fig.~\ref{fig:4tasks} illustrates these four tasks. We retain the same overall training protocol, including \emph{stair training} and randomized camera-pose sampling around the workspace center with radius, elevation, and azimuth sampled uniformly from \([0.7,1.2]\,\mathrm{m}\), \([30^\circ,60^\circ]\), and \([-90^\circ,90^\circ]\), respectively. As in the original benchmark, the standard evaluation setting uses held-out camera poses drawn from the same nominal distribution.  While this protocol is appropriate for measuring generalization within the support of the training distribution, it primarily tests interpolation across unseen poses within the nominal
camera-pose distribution and leaves open the question of robustness under genuine deployment shifts in camera placement and camera model. 

\subsubsection{Protocol Deviations}

We introduce three deliberate deviations from the original setup. First, we evaluate only in the randomized setting and omit the fixed setting used in the original benchmark. In fixed scenes, stable correlations between robot, table, and background structure can be exploited as visual shortcuts, making it more
difficult to isolate whether a policy has learned the underlying camera geometry. Restricting evaluation to the randomized setting therefore provides a stricter test of camera-aware generalization.

Second, whereas the original benchmark uses one camera for most tasks and two cameras for a subset of tasks, we extend each setting by one additional camera, yielding two-camera and three-camera configurations. This produces a more demanding multi-view setting and more directly evaluates the ability of the
policy to integrate information from several simultaneous viewpoints.

Third, rather than evaluating all six tasks, we focus on the four tasks described above that require three-dimensional object localization, orientation-sensitive grasping, and spatially precise object placement. These tasks place stronger demands on geometry-aware visual reasoning than predominantly planar pushing behaviors, for which camera geometry is less central to successful execution.

\subsubsection{Extended Camera-Shift Evaluation} To assess robustness, we additionally evaluate under changes in both camera model and camera placement. 

For intrinsic variation, we multiply the nominal focal lengths of each camera by a scalar factor sampled uniformly from $[0.9, 1.2]$ during training. During evaluation, we sweep focal-length scale factors from $0.8$ to $2.0$, i.e., from
$0.1$ below to $0.8$ above the training support. This range covers interpolation, moderate extrapolation, and a challenging stress-test regime while preserving valid image formation and task visibility.

For extrinsic variation, training remains confined to the nominal pose ranges
above, while evaluation progressively extends beyond their boundaries. 

\begin{figure}[htbp]
    \vspace{0.7em}
    \centering
    \begin{minipage}[t]{0.45\linewidth}
        \vspace{0pt}
        \centering
        \includegraphics[width=\linewidth]{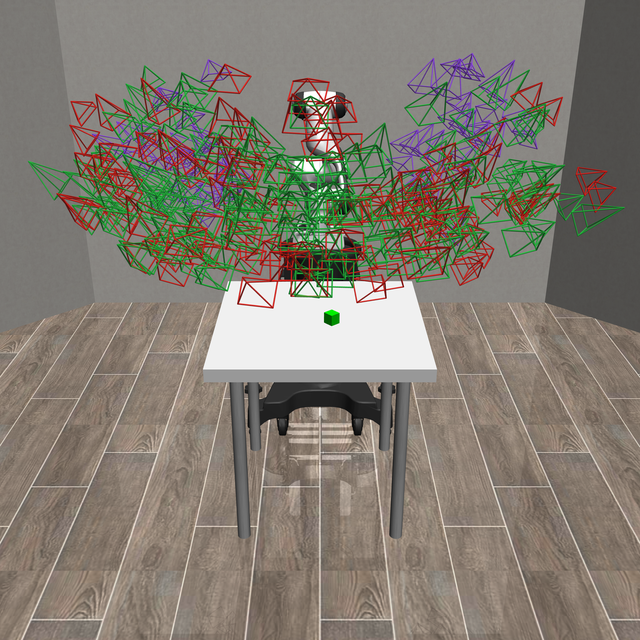}
        \par\vspace{0.3em}
        {\small Front View}
    \end{minipage}
    \hspace{-0.01\linewidth}
    \begin{minipage}[t]{0.45\linewidth}
        \vspace{0pt}
        \centering
        \includegraphics[width=\linewidth]{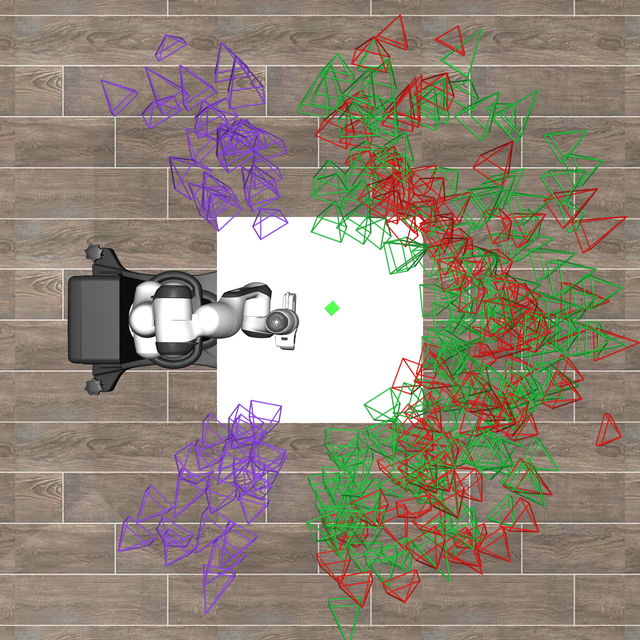}
        \par\vspace{0.3em}
        {\small Top View}
    \end{minipage}

    \caption{Camera-pose distributions. Green: training poses; red: nominal test poses; purple: additional camera-shift evaluation poses. Adapted from~\cite{pluckerpolicy}.}
    \label{fig:camera_distribution}
\end{figure}

Specifically, we consider moderate and extreme azimuth shifts in
\([-120^\circ,-70^\circ]\cup[70^\circ,120^\circ]\) and \([-135^\circ,-105^\circ]\cup[105^\circ,135^\circ]\), respectively; elevation
shifts in \([10^\circ,30^\circ]\) and \([70^\circ,90^\circ]\); radius shifts in
\([0.5,0.7]\,\mathrm{m}\) and \([0.3,0.7]\,\mathrm{m}\); and image-plane rotations
of \(+30^\circ\) and \(+60^\circ\). The selected ranges span increasing degrees of extrapolation, from moderate shifts near the training support to more extreme configurations, with bounds chosen to preserve task visibility: at elevations
below $10^\circ$, the table substantially occludes the workspace; at azimuths beyond $135^\circ$, the robot increasingly obstructs the manipulation area; and
at radii below $0.3\,\mathrm{m}$, the camera is too close to reliably keep the manipulated object within its field of view. For each multi-camera configuration, we evaluate cases in which all cameras
remain nominal, a single camera is shifted, or all cameras are shifted. Fig.~\ref{fig:camera_distribution} visualizes representative samples from the training, standard test, and shifted evaluation camera distributions. 

In addition to the main benchmark and camera-shift evaluations, we perform two auxiliary ablations on \emph{Lift} to study global generalization from sparse training views and local robustness around fixed camera configurations.

\subsubsection{Metrics and Evaluation Procedure}

We use binary task success rate as the primary evaluation metric. Each method is trained using three different seeds to reduce variability from the training process. For each seed and evaluation condition, we evaluate the three final training checkpoints over 50 episodes each and average their success rates, reducing sensitivity to checkpoint-level variation. We then report the mean success rate across the three training seeds with the standard error of the mean (SEM). Uncertainty is shown directly in all
figures using shaded regions or error bars. All methods are evaluated using the same training and evaluation procedure.
\section{RESULTS}

We first compare \textbf{Cam-GRIP} with image-only and Pl\"ucker-conditioned baselines in the standard benchmark setting across all four tasks. We then conduct controlled analyses on \emph{Lift} to study robustness under intrinsic shifts, extrinsic shifts, and limited camera coverage during training. This separates nominal benchmark performance from generalization under camera configurations that extend beyond, or lie near the boundary of, the training distribution.

\subsection{Standard Benchmark Performance}

\begin{figure}[htbp]
    \vspace{0.5em}
    \centering
    \includegraphics[width=0.99\linewidth]{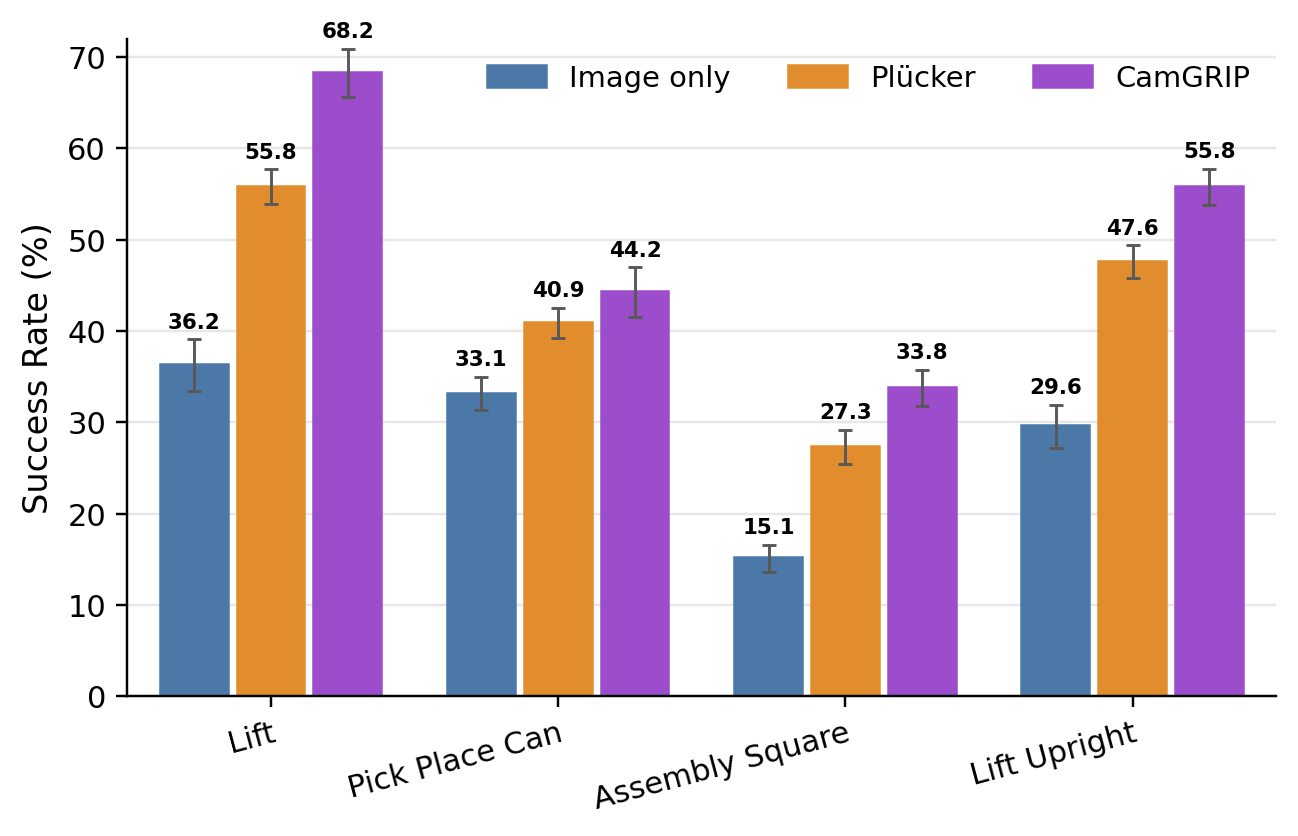}
    \caption{Standard benchmark success rates across four tasks. Cam-GRIP is compared with image-only ACT and Pl\"ucker-conditioned ACT.}
    \label{fig:main_results}
\end{figure}

Fig.~\ref{fig:main_results} compares Cam-GRIP with the image-only ACT baseline
and the Pl\"ucker-conditioned policy in the standard benchmark setting. Cam-GRIP
achieves the highest mean success rate on all four tasks. Its improvement over the
image-only baseline shows the benefit of explicit camera conditioning in
multi-view robot imitation. Moreover, its consistent improvement over the
Pl\"ucker-conditioned baseline indicates that performance varies not only with
access to calibration information but also with how camera geometry is integrated
into the policy. The consistent gains of Cam-GRIP suggest that relative projective conditioning provides a more effective geometric inductive bias for integrating multi-view observations in these manipulation tasks.

\subsection{Performance Under Intrinsic Shifts}

\begin{figure}[htbp]
    \centering
    \includegraphics[width=0.99\linewidth]{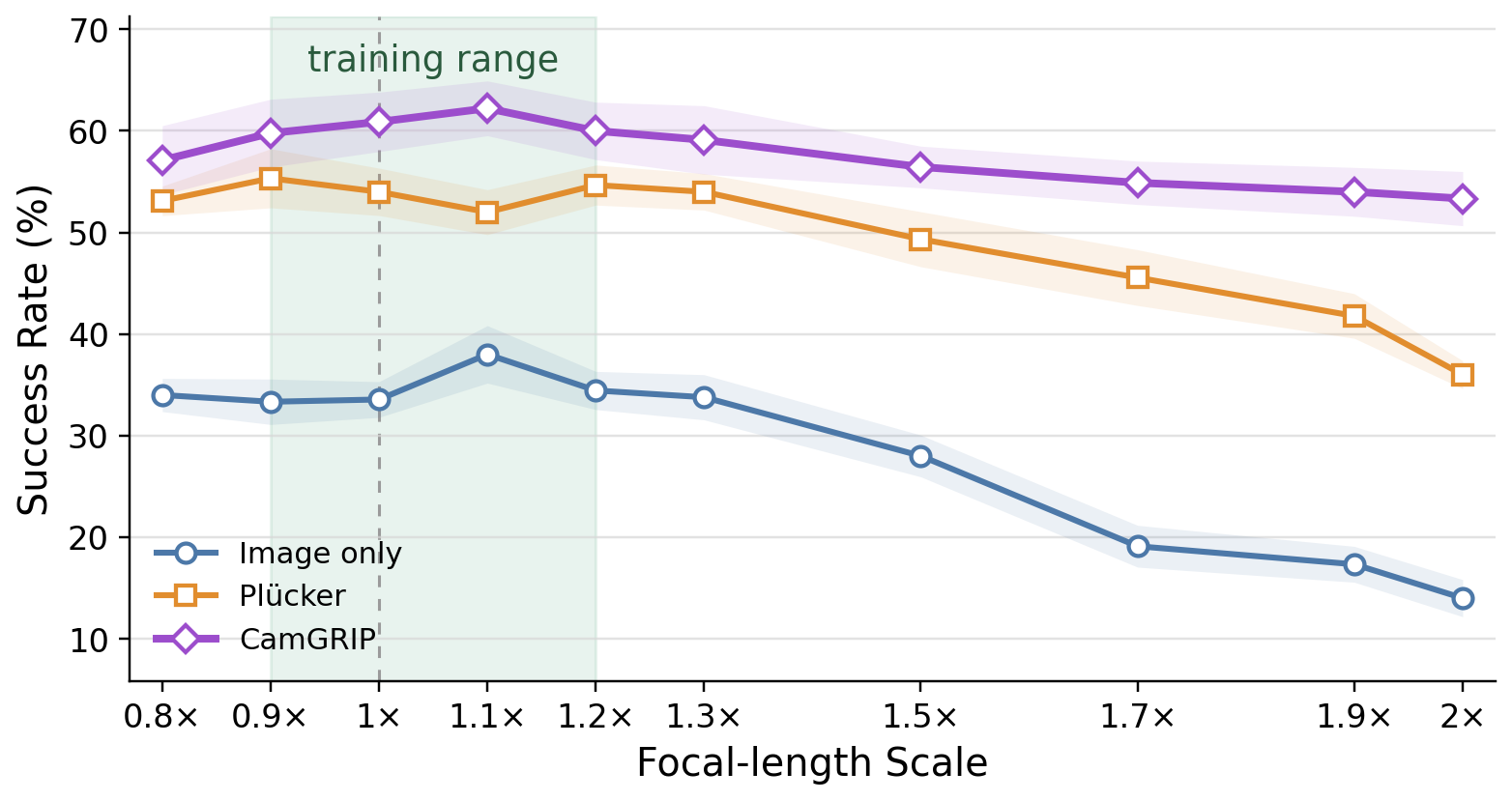}
    \caption{Success rates on \emph{Lift} under varying focal-length scale factors. The green shaded region denotes the training range.} 
    \label{fig:intrinsics_shift}
\end{figure}

We evaluate robustness to camera-intrinsic variation on \emph{Lift} by sweeping
the focal-length scale. Fig.~\ref{fig:intrinsics_shift} shows that Cam-GRIP and
the Pl\"ucker-conditioned baseline perform comparably within the training range,
\([0.9,1.2]\). Beyond this range, however, the image-only and
Pl\"ucker-conditioned policies exhibit progressively decreasing success rates as the focal length increases, whereas Cam-GRIP remains stable over the evaluated range. These results indicate that Cam-GRIP's advantage extends beyond the nominal range of camera intrinsics and is particularly pronounced under unseen intrinsic variation.

\subsection{Performance Under Extrinsic Shifts}

\begin{figure*}[t]
    \vspace{0.5em}
    \centering
    \includegraphics[width=0.99\textwidth]{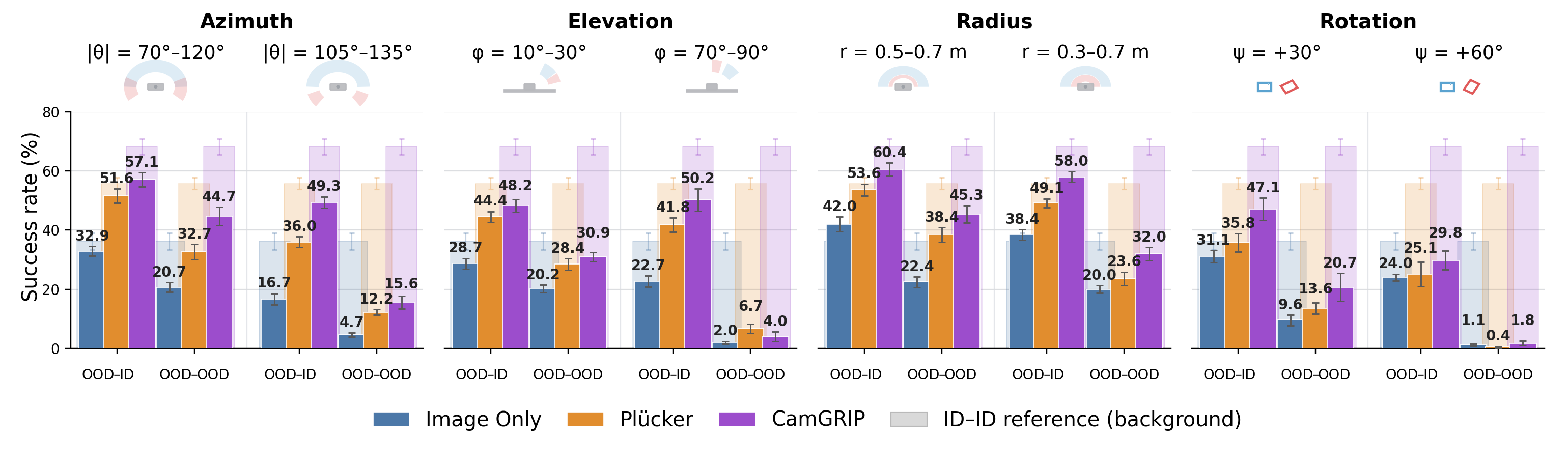}
    \caption{Success rates on \emph{Lift} under out-of-distribution camera-pose shifts in azimuth, elevation, radius, and image-plane rotation. In the camera schematics, blue denotes the in-distribution (ID) camera region and red the shifted out-of-distribution (OOD) region. OOD-ID shifts only the first camera, whereas OOD-OOD shifts both. Translucent bars show the ID-ID reference.}
    \label{fig:ood_camera_poses}
\end{figure*}

We further evaluate robustness to out-of-distribution camera poses on
\emph{Lift}. Fig.~\ref{fig:ood_camera_poses} summarizes results across shifts in azimuth, elevation, camera-to-workspace-center radius, and image-plane rotation. 

When one camera is shifted outside the nominal distribution while another remains
nominal, Cam-GRIP generally maintains the highest absolute success rate among the evaluated methods. This indicates that relative projective conditioning remains effective when the policy
can combine a shifted view with a nominal reference view. 

When all cameras are shifted simultaneously, all methods experience substantial performance drops. Nevertheless, Cam-GRIP typically retains an absolute success-rate advantage over the image-only and Pl\"ucker-conditioned
baselines, although the gap narrows in the most extreme configurations. We further discuss this degradation under simultaneous all-camera shifts in
Section~\ref{sec: Discussion and Limitations}.

\subsection{Ablations on Camera Coverage and Local Perturbations}

We perform two auxiliary ablations on \emph{Lift} to study how the methods depend on training camera coverage. The first varies the number of distinct training camera configurations and evaluates on the standard held-out pose distribution. The second examines sensitivity to small perturbations around a fixed two-camera training setup.

\paragraph{Global generalization from sparse views}

\begin{figure}[t]
    \centering
    \includegraphics[width=0.95\linewidth]{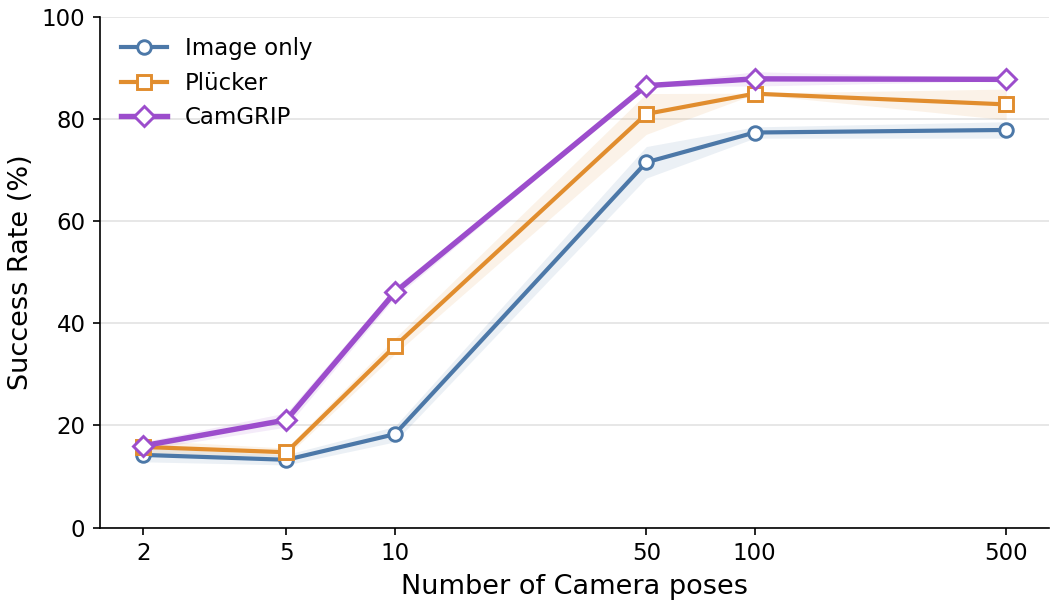}
    \caption{Ablation on training camera coverage for \emph{Lift}. Success rate vs.\
number of distinct training camera configurations.}
    \label{fig:camera_count_ablation}
\end{figure}

Fig.~\ref{fig:camera_count_ablation} reports success rate as a function of the number of distinct training camera configurations. With only two configurations, all methods achieve low success, indicating that neither representation can support reliable interpolation across the full pose space from such sparse coverage. As the number of training configurations increases, Cam-GRIP improves more rapidly and reaches higher success rates with fewer cameras than both baselines. As coverage grows further, the gap narrows as all methods approach saturation.

This suggests that relative projective conditioning makes more effective use of limited camera-pose diversity, but does not eliminate the need for sufficient visual coverage during training.

\begin{figure}[t]
    \centering
    \includegraphics[width=0.75\linewidth]{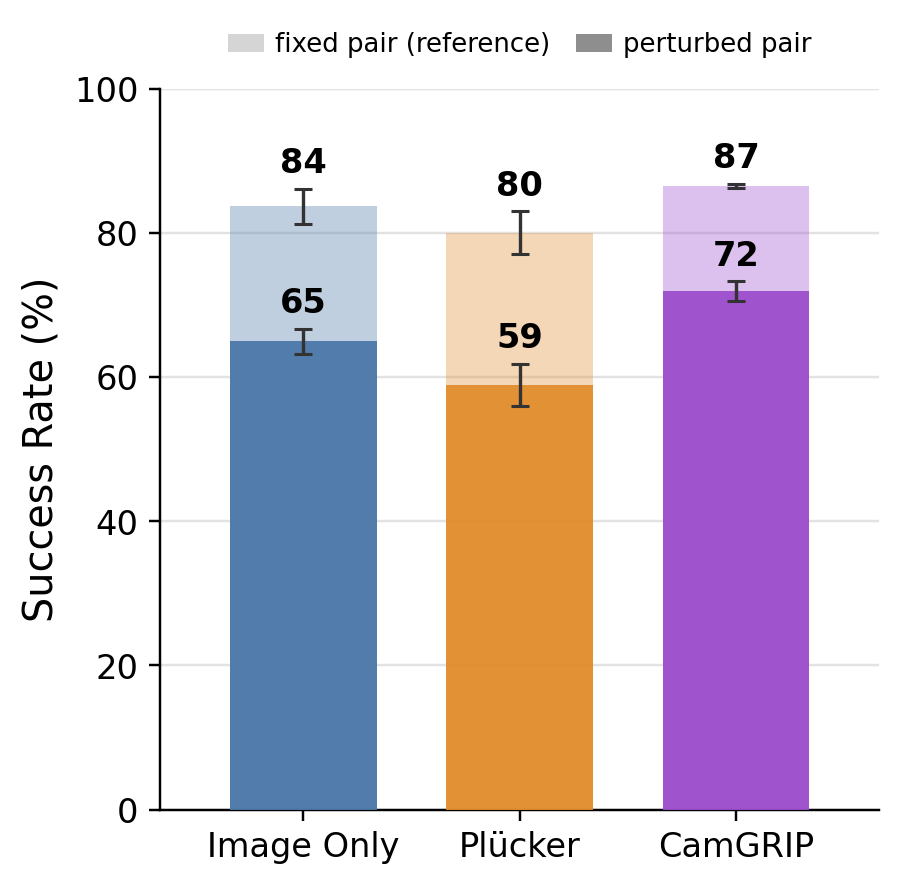}
    \caption{Ablation on local robustness for \emph{Lift}. Success rate for a fixed two-camera training pair (reference) and perturbed versions with small jitter in azimuth, elevation, radius, and image-plane rotation.}
    \label{fig:fixed_camera_perturbation}
\end{figure}

\paragraph{Local robustness around fixed views}
Fig.~\ref{fig:fixed_camera_perturbation} analyzes a fixed two-camera setting in which policies are trained on a single camera pair and evaluated on the same pair and on slightly perturbed versions (independent jitter in azimuth, elevation, radius, and image-plane rotation). On the nominal pair, all methods perform comparably, with Cam-GRIP slightly stronger. Under perturbations, Cam-GRIP retains the highest success rate, while the Pl\"ucker-conditioned policy degrades most substantially.

In this narrow regime, the image-only policy can remain relatively stable because visual appearance changes only modestly. The Pl\"ucker-conditioned policy, however, receives altered geometric inputs even for small camera changes and, when trained on a single fixed pair, appears more sensitive to the limited set of calibration values observed during training. Cam-GRIP is more stable, suggesting that relative projective conditioning may provide a less brittle basis for local camera generalization.

\subsection{Discussion and Limitations} \label{sec: Discussion and Limitations}

Across the standard benchmark and controlled shift evaluations, Cam-GRIP achieves
the strongest overall performance and generally maintains the highest absolute
success rates under changes in camera intrinsics and extrinsics. Together,
these results support our hypothesis that conditioning multi-view attention on relative projective camera geometry provides a useful geometric inductive bias.

One possible explanation is the difference in how the two geometry-aware methods incorporate calibration. Pl\"ucker maps provide token-wise, absolute ray geometry
in a common coordinate frame, whereas PRoPE injects relative projective relationships between full camera frustums directly into attention, incorporating both intrinsic and extrinsic calibration. This relative projective formulation may provide a more stable basis for cross-view
feature interaction. The steady gains in the nominal setting and the higher absolute success rates under intrinsic and extrinsic shifts are consistent with this interpretation.

The results also distinguish geometry-aware multi-view conditioning from complete invariance of the underlying visual policy to radically unfamiliar observations. When all cameras are shifted far beyond the training distribution, performance
declines substantially for every method. In this regime, the limiting factor is not only the camera representation, but the base policy's ability to generalize to radically unfamiliar visual observations. Achieving robustness to such extreme appearance shifts is beyond the scope of this paper.


\section{CONCLUSIONS}

In this work, we studied how camera geometry should be represented within
multi-view robot imitation policies to improve robustness to unseen camera
configurations. To this end, we introduced Cam-GRIP, which conditions a
transformer-based imitation policy on a relative projective representation of
calibrated cameras. We instantiated Cam-GRIP in ACT~\cite{zhao2023act} and
evaluated it on a standard multi-view benchmark, extended with controlled
shifts in camera intrinsics and extrinsics to probe generalization beyond the
nominal training distribution.

Our experiments answer this question directly: conditioning multi-view
attention on relative projective camera geometry consistently outperforms both
image-only and Pl\"ucker-conditioned baselines, achieving higher
absolute success rates under both nominal and shifted camera configurations. These results indicate that relative projective conditioning
provides a more effective geometric inductive bias for multi-view robot
imitation than absolute ray-based conditioning. Because camera calibration is
routinely available in multi-camera setups, this form of conditioning offers a
low-cost path to viewpoint robustness without additional data collection or
retraining.

Since the conditioning
mechanism is localized to the multi-view transformer, the same relative
projective conditioning can in principle be applied to other transformer-based
multi-view policies beyond the ACT instantiation studied here.

Despite these findings, performance still degrades when all cameras are moved to substantially shifted viewpoints, indicating that geometry-aware conditioning alone
does not resolve the broader challenge of generalizing to highly unfamiliar visual
observations. Addressing this will likely require complementary training
strategies and visual representations that improve robustness under severe
appearance shifts.








\bibliographystyle{IEEEtran}
\bibliography{references}

\end{document}